\pdfoutput=1
\documentclass[conference]{IEEEtran}
\usepackage{times}
\usepackage[numbers,sort&compress]{natbib}

\usepackage{graphicx}
\usepackage{amsmath}
\usepackage{amssymb}
\usepackage{mathtools}
\usepackage{booktabs}
\usepackage{multirow}
\usepackage{makecell}
\usepackage{array}
\usepackage{tabularx}
\usepackage{colortbl}
\usepackage{xspace}
\let\labelindent\relax
\usepackage{enumitem}
\usepackage{algorithm}
\usepackage{algpseudocode}

\algrenewcommand{\algorithmicrequire}{\textbf{Input:}}
\algrenewcommand{\algorithmicensure}{\textbf{Output:}}

\newcolumntype{L}{>{\raggedright\arraybackslash}X}
\newcolumntype{Y}{>{\centering\arraybackslash}X}

\definecolor{tablerowgray}{RGB}{234,232,238}
\definecolor{memblue}{RGB}{40,82,125}
\definecolor{memteal}{RGB}{22,133,127}

\newcommand{\method}{Phys-ICL\xspace}

\newcommand{\vs}{\textit{vs.}\@\xspace}

\usepackage[bookmarks=true,hidelinks]{hyperref}
\hypersetup{
   pdftitle={MXI-PhysICL: Adapting Robotic Manipulation to Unseen Physics from Routine Interactions},
   pdfauthor={Shihao Zhou, Feng Yan, Jialong Peng, Rongji Li, Lin Ma, Chao Yang},
   pdfsubject={Robotics and Manipulation},
   pdfkeywords={Robotic Manipulation, In-Context Learning, World-Action Models, Physical Adaptation}
}
\usepackage[capitalize,noabbrev]{cleveref}
\crefname{algorithm}{Algorithm}{Algorithms}

\title{MXI-PhysICL: Adapting Robotic Manipulation to Unseen Physics from Routine Interactions}

\author{\IEEEauthorblockN{Shihao Zhou, Feng Yan, Jialong Peng, Rongji Li, Lin Ma$^{*}$, Chao Yang}
\IEEEauthorblockA{1011.ai \qquad $^{*}$Corresponding author}}

\begin{document}
\maketitle

\begin{abstract}
Adapting manipulation to unseen mass, payload offset, and friction typically requires exploratory probing or online rollouts, yet visuomotor in-context learning (ICL) treats prompts as semantic demonstrations and fails when identical shells hide distinct mechanics.
In routine workflows, lifting an object exposes load offset through wrist torque, and a clearing push reveals friction through sliding deceleration.
We introduce \method to compose routine interaction histories with fixed weights and calibrate a distinct manipulation skill on the first attempt without dedicated probing.
Crucially, linear parameter decodability alone does not ensure calibrated braking unless context is grounded in state response differences rather than scalar parameter labels.
Built on a pretrained video diffusion transformer, \method encodes intra-clip motion differentials alongside proprioception into a shared context bank through residual projections initialized near zero.
During training, attention masking isolates action flow matching from a counterfactual probe branch, and a detached identifiability gate downweights unexcited physical coordinates.
Against action-only ICL, \method lifts planar sliding on unseen physics by +33.8 points and narrow-rail placement across seeds by +24.2 points.
Without privileged labels, it beats privileged system identification on the same seed by +10.8 points and lifts ContextWorld Reacher Mass accuracy by +28.7 points.
\end{abstract}

\IEEEpeerreviewmaketitle

\section{Introduction}
\label{sec:intro}

\begin{figure}[t]
  \centering
  \includegraphics[width=\columnwidth]{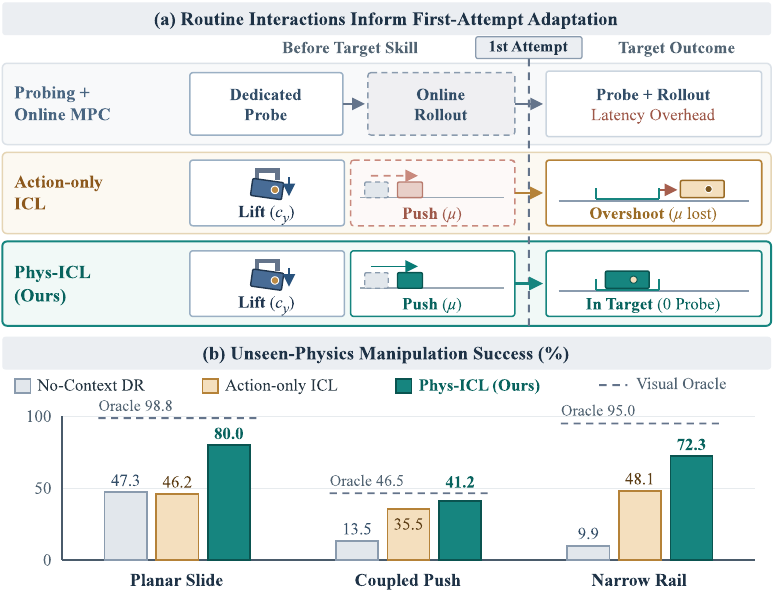}
  \caption{\textbf{Routine interactions inform physical adaptation.} \textbf{(a)} Probing calibration adds exploratory actions and online rollouts. Given identical Lift and Push clips, action-only ICL loses visual friction cues and overshoots upright, whereas \method stops inside the target bracket with fixed weights. \textbf{(b)} Unseen-physics success across three manipulation benchmarks relative to visual Oracle ceilings.}
  \label{fig:teaser}
\end{figure}

Two visually identical opaque containers can demand opposite balance and braking on a narrow rail.
A shifted internal load tips one container during launch, whereas a smoother base carries another upright past the target.
Generalist visuomotor policies built with action diffusion or flow matching~\cite{chi2023diffusionpolicy,kim2024openvla,black2024pi0,nvidia2025cosmospredict2,kim2026cosmospolicy} generalize across semantic tasks yet cannot infer hidden mechanics from static images.
System identification adapters inspired by rapid motor adaptation~\cite{kumar2021rma} estimate latent extrinsics from history, and calibrated world models pair exploratory interactions with online rollout planning~\cite{luo2026physicalworld,wang2026icwm}, adding probing or planning overhead (\cref{fig:teaser}a).

In-context learning (ICL)~\cite{fu2024icrt,vosylius2024instantpolicy,zhou2026zerowam,zhou2025xicm} conditions policies on trajectory prompts at deployment without weight updates, yet prior robotic formulations assume static appearance specifies contact forces.
Before launching a container onto a rail, routine upstream handling on the same object already spans complementary mechanical nullspaces without dedicated probing.
Lifting induces wrist roll torque governed by load offset, and a clearing push exposes sliding deceleration governed by friction, going beyond repeating one skill or tracking actuator gains~\cite{pinon2026lememoire,chen2026zeva,yang2026crosscontroller,wang2026echo}.

\begin{figure*}[t]
  \centering
  \includegraphics[width=\textwidth]{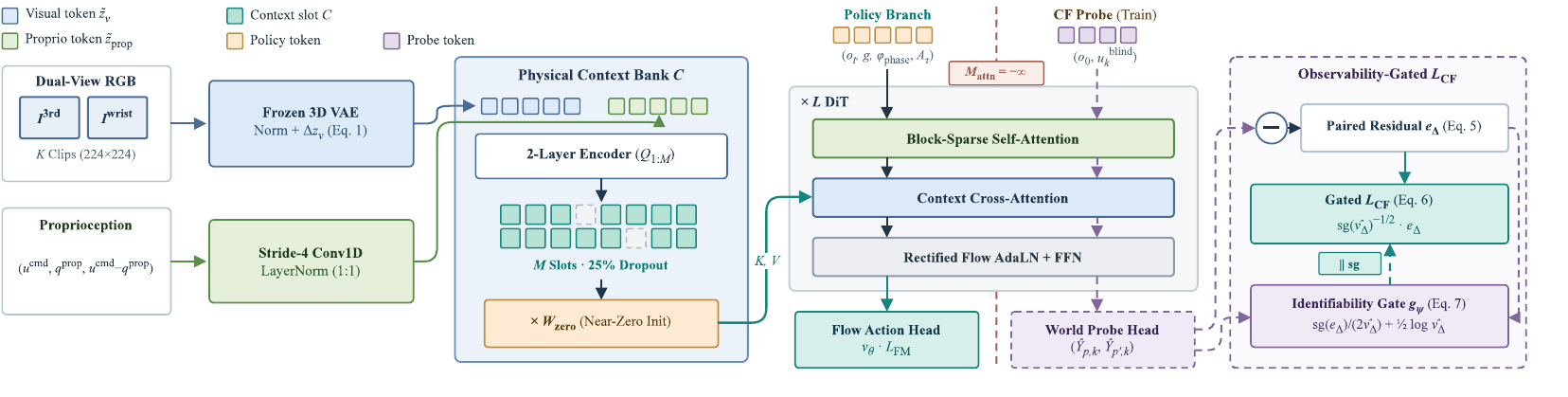}
  \caption{\textbf{Overall architecture of \method.} Dual-view 3D VAE latents combine standardized appearance with temporal differences relative to frame $1$ (\cref{eq:visnorm}), paired with body-frame proprioception in an $M$-slot Context Bank $C$ with $25\%$ dropout and near-zero projection $W_{\text{zero}}$. Across all $L$ DiT blocks, a block-sparse mask ($\mathcal{M}_{\text{attn}}=-\infty$) isolates the flow-matching policy branch from a training counterfactual probe branch queried by $u_k^{\text{blind}}$, supervised via gated $\mathcal{L}_{\text{CF}}$ (\cref{eq:cf_gated}) and detached gate $g_\psi$ (\cref{eq:id_gate}).}
  \label{fig:overview}
\end{figure*}

Two obstacles separate routine interaction history from feedback control across skills.
First, under action imitation or unpaired world modeling, strong proprioceptive roll cues overwrite subtle visual deceleration during context encoding and restrict \textbf{in-context physical adaptation} to the dominant modality.
Second, linear parameter decodability does not guarantee actionable control: regressing physical parameters from context recovers friction decoding yet fails to ground representations in braking trajectories.

To overcome both obstacles, \textbf{\method} encodes temporal motion differentials alongside proprioception into a shared \textbf{context bank} injected via residual projections initialized near zero.
Attention masking isolates the active \textbf{policy branch} from a training \textbf{counterfactual probe branch}, and a detached \textbf{identifiability gate} downweights unexcited physical coordinates without privileged labels.
Routing paired trajectory differences through this bottleneck preserves complementary cues and grounds them in control (\cref{fig:teaser}b).
On Narrow-Rail Placement, \method lifts success across seeds from 48.1\% to 72.3\% and reaches 80.8\% on seed 42 versus 70.0\% for privileged parameter regression.
Our contributions are threefold:
\begin{itemize}[leftmargin=1.2em,itemsep=1pt,topsep=1.5pt]
    \item We formulate physical adaptation across distinct manipulation skills on the first attempt from routine prior interactions without dedicated probing on three visually disentangled benchmarks.
    \item We propose \textbf{\method} to combine motion-differential context encoding with isolated counterfactual probing and detached identifiability gating under conditional optimality guarantees.
    \item Manipulation and ContextWorld evaluations, decodability probes, and history swaps show that paired response supervision grounds latent physics in control and outperforms privileged parameter regression.
\end{itemize}

\section{Related Work}
\label{sec:related}

\subsection{Visuomotor Foundation Models}
Generalist visuomotor policies generate multimodal actions via diffusion or flow matching~\cite{chi2023diffusionpolicy,lipman2023flowmatching,kim2024openvla,black2024pi0}.
Video models~\cite{nvidia2025cosmospredict2} and latent planners such as DINO-WM~\cite{zhou2025dinowm} supply spatiotemporal priors for control~\cite{kim2026cosmospolicy}, and Zero-WAM~\cite{zhou2026zerowam} jointly predicts video latents and actions.
Unpaired prediction expends capacity on static scenes and shared arm motion, leaving policies insensitive to contact parameters~\cite{an2026contextworld}; \method pairs probes from matched resets to isolate object divergence.

\subsection{Robotic In-Context Learning}
Robotic ICL adapts behavior from prompts without gradient updates via token modeling in ICRT~\cite{fu2024icrt}, graph diffusion in Instant Policy~\cite{vosylius2024instantpolicy}, and dynamics-guided retrieval in X-ICM~\cite{zhou2025xicm}.
Architectures with episodic memory including LeM{\'e}moire~\cite{pinon2026lememoire} and Zeva~\cite{chen2026zeva} accumulate rollouts or transfer causal experience across tasks.
\method instead composes inertial and frictional cues from routine operations on one object to execute a distinct primitive on the first attempt.

\subsection{Physical Dynamics Calibration}
Rapid Motor Adaptation~\cite{kumar2021rma} distills a latent extrinsics encoder coupled with the policy from proprioception.
Cross-Controller Transfer~\cite{yang2026crosscontroller} and ECHO~\cite{wang2026echo} adapt to gains, payloads, and contact events from command and motion histories.
PhysiCalWorld~\cite{luo2026physicalworld} extracts reusable physics descriptors via exploratory probing for online CEM planning, and ICWM~\cite{wang2026icwm} infers dynamics from autonomous interactions; \method reuses routine skills directly for feedback control without online rollouts.

\section{Method}
\label{sec:method}

Each component of \method resolves a specific failure between raw interaction history and executed control (\cref{fig:overview}).
Temporal motion differencing prevents static scene appearance from drowning visual deceleration, and isolated branch attention routes every physical cue through a shared context bank.
Paired trajectory differencing then strips shared arm motion as a detached gate attenuates physical coordinates left unexcited by the history.

\subsection{Problem Formulation}
\label{sec:formulation}
An object and support surface are governed by an unobserved parameter vector $p \in \mathcal{P}$ comprising mass $m$, center of mass $(c_x, c_y)$, and spatially varying friction $\boldsymbol{\mu}$.
All instances in $\mathcal{P}$ share identical 3D geometry and reflectance, rendering $p$ unidentifiable from static images.
Before the target skill, the robot completes $K \ge 1$ routine operations $H_p = \{H_p^{(k)}\}_{k=1}^K$ under compliant controllers without access to $p$, recording dual views $(I^{\text{3rd}}, I^{\text{wrist}})$, setpoints $u^{\text{cmd}}$, and proprioception $q^{\text{prop}}$.

From an independent reset $o_0$ with goal $g$ in a distinct primitive family, policy $\pi_\theta(A_t \mid H_p, o_t, g)$ generates closed-loop chunks $A_t \in \mathbb{R}^{H_a \times d_a}$ on the first attempt with fixed weights.
Within a contact mode, each prior primitive $k$ induces a local observation mapping $\mathcal{O}_k(p)$ with Jacobian nullspace $\ker(D\mathcal{O}_k(p))$.
Lifting excites roll torque via $(m, c_y)$ with friction $\boldsymbol{\mu}$ in $\ker(D\mathcal{O}_k(p))$, whereas pushing excites deceleration via $\boldsymbol{\mu}$ without vertical load cues.
A target response $F_{\text{target}}(p)$ sensitive to balance and braking becomes locally identifiable once $\bigcap_{k=1}^K \ker(D\mathcal{O}_k(p)) \subseteq \ker(DF_{\text{target}}(p))$.

\subsection{Motion-Differential Context Encoding}
\label{sec:bank}
Static background variance in raw video latents overwhelms cross-attention and drowns subtle sliding deceleration when concatenated directly with proprioception.
A frozen causal 3D video VAE~\cite{nvidia2025cosmospredict2} maps each clip in $H_p$ into spatiotemporal latents $z_v \in \mathbb{R}^{L_v \times C_z \times H_z \times W_z}$ pooled into compact token grids.
To isolate object motion without segmentation masks, we concatenate standardized appearance latents with temporal differences relative to the initial frame $z_{v,1}$ inside each clip:
\begin{equation}
\tilde{z}_{v,\ell} = \Big[\, \frac{z_{v,\ell} - \bar{\mu}_v}{\bar{\sigma}_v + \epsilon} \;\Big\|\; \frac{(z_{v,\ell} - z_{v,1}) - \bar{\mu}_\Delta}{\bar{\sigma}_\Delta + \epsilon} \,\Big],
\label{eq:visnorm}
\end{equation}
using training channel statistics $(\bar{\mu}_v, \bar{\sigma}_v)$ and $(\bar{\mu}_\Delta, \bar{\sigma}_\Delta)$ over $\ell \in \{1, \dots, L_v\}$.
Evaluating $z_{v,\ell} - z_{v,1}$ within clip boundaries prevents workspace resets from introducing spurious displacement artifacts.
Proprioceptive streams $(u^{\text{cmd}}, q^{\text{prop}}, u^{\text{cmd}} - q^{\text{prop}})$ in the initial body frame pass through a temporal convolution of stride four and separate LayerNorm layers to align token rates and scales.

A two-layer Transformer encoder fuses multimodal tokens across all $K$ clips, and $M$ learnable queries $Q_{1:M}$ read out a shared \textbf{context bank} $C \in \mathbb{R}^{M \times D}$:
\begin{equation}
C = W_{\text{zero}}\big(\operatorname{CrossAttn}(Q_{1:M},\, \operatorname{Enc}([\tilde{z}_v; \tilde{z}_{\text{prop}}]))\big).
\label{eq:context_bank}
\end{equation}
Masking one quarter of the slots during training discourages downstream heads from partitioning $C$ into private slots.
Following ControlNet~\cite{zhang2023controlnet}, output projection $W_{\text{zero}}$ is initialized near zero with zero bias to preserve pretrained DiT attention at step zero and retain backward encoder gradients.

\begin{algorithm}[t]
\caption{\method Procedure}
\label{alg:phys_icl}
\footnotesize
\begin{algorithmic}[1]
\Require Routine clips $H_p = \{H_p^{(k)}\}_{k=1}^K$, goal $g$, chunk $H_a$, horizon $T_{\max}$, flow steps $S$
\Ensure Closed-loop control with fixed parameters
\Statex \textbf{Training} (twin-reset pair $(p, p')$ at shared $o_0$ under blind probe $u_k^{\text{blind}}$):
\For{$q \in \{p, p'\}$}
  \State Encode differential tokens $(\tilde{z}_v, \tilde{z}_{\text{prop}})$ (\cref{eq:visnorm}) into Bank $C_q$ (\cref{eq:context_bank})
  \State Evaluate masked policy loss $\mathcal{L}_{\text{FM}}$ (\cref{eq:l_fm}) and probe prediction $\hat{Y}_{q,k}$
\EndFor
\State Compute residual $e_\Delta$ (\cref{eq:residual}), clamped scale $\hat{\nu}_\Delta$, and update via $\mathcal{L}_{\text{total}}$ (\cref{eq:total_loss})
\Statex \textbf{Deployment} (prune probe branch and $g_\psi$; freeze weights):
\State Encode $C_p$ once from routine history $H_p$ in initial end-effector frame
\For{step $t = 0, H_a, 2H_a, \dots$ with $\phi_{\text{phase}} = t / T_{\max}$}
  \State Integrate $S$-step flow $v_\theta(A_\tau, \tau \mid C_p, o_t, g, \phi_{\text{phase}})$ and average spatial replicas to execute $A_t \in \mathbb{R}^{H_a \times d_a}$
\EndFor
\end{algorithmic}
\end{algorithm}

\subsection{Isolated Counterfactual Probing}
\label{sec:isolation}
Action imitation alone can still satisfy composite demonstrations via clean wrist torque and discard noisier visual friction cues, and an unmasked world head inside the same sequence can read policy tokens that leak the target action.
We therefore isolate policy and probe token sequences across all $L$ blocks of the pretrained video DiT~\cite{kim2026cosmospolicy} as both branches attend to the shared bank $C$.
At rectified-flow time $\tau \in [0, 1]$~\cite{lipman2023flowmatching}, the \textbf{policy branch} takes $(C, o_t, g, \phi_{\text{phase}}, A_\tau, \tau)$ with $A_\tau = (1 - \tau)\boldsymbol{\epsilon} + \tau A_t^\star$ tiled across spatial video DiT tokens and minimizes velocity error:
\begin{equation}
\mathcal{L}_{\text{FM}} = \mathbb{E}_{\tau, \boldsymbol{\epsilon}}\Big[\big\|v_\theta(A_\tau, \tau \mid C, o_t, g, \phi_{\text{phase}}) - (A_t^\star - \boldsymbol{\epsilon})\big\|_2^2\Big],
\label{eq:l_fm}
\end{equation}
where $\phi_{\text{phase}} = t / T_{\max}$ indexes normalized episode progress from a fixed horizon clock.
In parallel, a training \textbf{counterfactual probe branch} receives $(C_p, o_0, u_k^{\text{blind}})$, with blind command $u_k^{\text{blind}}$ sampled independently of $p$ and $A_t^\star$, to predict future visual and proprioceptive latents along with motion differentials $\hat{Y}_{p,k} = f_\theta(C_p, o_0, u_k^{\text{blind}})$.
Bidirectional self-attention masks $\mathcal{M}_{\text{attn}} = -\infty$ block direct token exchange between branches so $C_p$ serves as the sole per-instance bridge carrying physical evidence.

\begin{table*}[t]
  \caption{\textbf{Closed-loop manipulation performance} on unseen physics: Success Rate ($\text{SR}, \%$), Error ($\text{cm}$), Counterfactual Flip Rate ($\text{CCFR}, \%$), and Swap Win Rate ($\text{CF Win}, \%$) over $260$ seed-$42$ or $780$ $3$-seed episodes (mean $\pm$ sample SD across seeds $42$--$44$).}
  \label{tab:main_closed_loop}
  \centering
  \footnotesize
  \setlength{\tabcolsep}{3.7pt}
  \begin{tabularx}{\textwidth}{@{}Lcccccccccc@{}}
    \toprule
    \multirow{2}{*}{\textbf{Method}} & \multicolumn{3}{c}{\textbf{Planar Impulse Sliding}} & \multicolumn{3}{c}{\textbf{Coupled Eccentric Pushing ($3$-Seed)}} & \multicolumn{4}{c}{\textbf{Narrow-Rail Placement (Lift+Push)}} \\
    \cmidrule(lr){2-4} \cmidrule(lr){5-7} \cmidrule(lr){8-11}
     & SR $\uparrow$ & Err $\downarrow$ & CCFR $\uparrow$ & SR $\uparrow$ & Err $\downarrow$ & CF Win $\uparrow$ & SR$_{42}$ $\uparrow$ & $3$-Seed SR $\uparrow$ & Err$_{42}$ $\downarrow$ & CCFR$_{42}$ $\uparrow$ \\
    \midrule
    No-Context DR~\cite{kim2026cosmospolicy} & $47.3$ & $3.50$ & $0.0$ & $13.5 \pm 1.7$ & $5.27$ & $52.7$ & $10.0$ & $9.9 \pm 2.3$ & $3.36$ & $0.0$ \\
    Action-only ICL~\cite{yang2026crosscontroller} & $46.2$ & $3.42$ & $2.0$ & $35.5 \pm 2.6$ & $2.92$ & $83.3$ & $47.7$ & $48.1 \pm 4.1$ & $2.96$ & $26.0$ \\
    \rowcolor{tablerowgray}
    \textbf{\method (Ours)} & $\mathbf{80.0}$ & $\mathbf{1.89}$ & $\mathbf{56.0}$ & $\mathbf{41.2 \pm 2.0}$ & $\mathbf{2.44}$ & $\mathbf{94.0}$ & $\mathbf{80.8}$ & $\mathbf{72.3 \pm 10.3}$ & $\mathbf{1.55}$ & $\mathbf{60.0}$ \\
    \midrule
    Privileged Oracle (GT $p$)$^\ddagger$ & $98.8$ & $0.88$ & $98.0$ & $46.5$ & $2.18$ & $96.0$ & $95.0$ & $95.0^\ddagger$ & $0.98$ & $80.0$ \\
    \bottomrule
  \end{tabularx}
  \vspace{1pt}
  \raggedright{\scriptsize Default ($M=16, \lambda_{\text{CF}}=0.20$) ranks first over $M \in \{4, 8, 16, 32\}$ at fixed $\lambda_{\text{CF}}$ on both validation physics splits ($45.6\%$ Coupled Pushing, $81.3\%$ Narrow-Rail; $63.4\%$ mean). $^\ddagger$Fixed single-seed reference. Same $260$ cases ($20$ unseen physics IDs) evaluated per seed; pooled conditional McNemar \vs Action-only ICL: $p = 8.1\times 10^{-3}$ and $p = 1.1\times 10^{-23}$.}
\end{table*}

\subsection{Observability-Gated Counterfactual Objective}
\label{sec:objective}
Predicting single futures in isolation expends model capacity on static tabletop geometry and shared arm motion:
\begin{equation}
\mathcal{L}_{\text{traj}} = \frac{1}{2}\sum_{q \in \{p, p'\}} \operatorname{SmoothL1}\big(\hat{Y}_{q,k},\, Y_{q,k}\big).
\label{eq:l_traj}
\end{equation}
During training, pairing $(p, p')$ reset to identical simulator state $o_0$ under blind probe $u_k^{\text{blind}}$ cancels shared arm kinematics via $\Delta\hat{Y}_{p,p',k} = \hat{Y}_{p,k} - \hat{Y}_{p',k}$ and $\Delta Y_{p,p',k} = Y_{p,k} - Y_{p',k}$ across $d_Y$ channels:
\begin{equation}
e_\Delta = \frac{1}{d_Y}\big\|\Delta\hat{Y}_{p,p',k} - \Delta Y_{p,p',k}\big\|_2^2.
\label{eq:residual}
\end{equation}

In heterogeneous histories, $u_k^{\text{blind}}$ often queries an unexcited coordinate in $\ker(D\mathcal{O}_k(p))$, such as planar sliding given pure vertical lift clips.
Minimizing unweighted $e_\Delta$ fits sensor noise on unexcited pairs, whereas coupled Gaussian log-scale weighting induces $\hat{\nu}_\Delta^{-1}$ mean gradient singularities~\cite{seitzer2022betanll}.
An \textbf{identifiability gate} $g_\psi(Z)$ over detached probe readouts $Z = (\operatorname{sg}(h_{p,k}), \operatorname{sg}(h_{p',k}), u_k^{\text{blind}})$ predicts clamped positive residual scale $\hat{\nu}_\Delta \in [\nu_{\min}, \nu_{\max}]$ via two decoupled losses:
\begin{align}
\mathcal{L}_{\text{CF}} &= \mathbb{E}\Big[\,\operatorname{sg}(\hat{\nu}_\Delta)^{-1/2} \, e_\Delta \,\Big], \label{eq:cf_gated}\\
\mathcal{L}_{\text{id}} &= \mathbb{E}\Big[\, \frac{\operatorname{sg}(e_\Delta)}{2\,\hat{\nu}_\Delta} + \frac{1}{2}\log \hat{\nu}_\Delta \,\Big]. \label{eq:id_gate}
\end{align}
Detaching $\operatorname{sg}(\hat{\nu}_\Delta)$ stops predictor errors from inflating $\hat{\nu}_\Delta$, and $\operatorname{sg}(e_\Delta)$ blocks scale gradients from corrupting the shared backbone.

\smallskip\noindent\textbf{Proposition 1 (Conditional Optimality).}
\emph{Given independent pairs $(p, p')$ at shared $o_0$, \cref{eq:cf_gated} minimizes pointwise risk at $\Delta\hat{Y}^\star = \mathbb{E}[Y_{p,k} \mid X_p] - \mathbb{E}[Y_{p',k} \mid X_{p'}]$ with $X_q = (H_q, o_0, u_k^{\text{blind}})$.}
\emph{For fixed $\Delta\hat{Y}$ and $\hat{\nu}_\Delta \in [\nu_{\min}, \nu_{\max}]$, \cref{eq:id_gate} attains $\hat{\nu}_\Delta^\star = \operatorname{clip}(\mathbb{E}[e_\Delta \mid Z], \nu_{\min}, \nu_{\max})$.}
Strict positivity of $\operatorname{sg}(\hat{\nu}_\Delta)^{-1/2}$ preserves the conditional mean of squared error, and $\partial\mathcal{L}_{\text{id}}/\partial\log\hat{\nu}_\Delta = -\mathbb{E}[e_\Delta \mid Z]/(2\hat{\nu}_\Delta) + 1/2 = 0$ calibrates $\hat{\nu}_\Delta^\star$.
When $Y_{q,k}$ depends only on an unexcited coordinate independent of $H_q$, both conditional means coincide so $\Delta\hat{Y}^\star = \mathbf{0}$ and large $\hat{\nu}_\Delta^\star$ attenuates gradients; sampling pre-contact pairs across distinct instances $(p \neq p')$ prevents $h_{p,k} = h_{p',k}$ clip identity shortcuts.
Combining policy and probe terms yields the complete training objective:
\begin{equation}
\mathcal{L}_{\text{total}} = \mathcal{L}_{\text{FM}} + \lambda_{\text{traj}}\mathcal{L}_{\text{traj}} + \lambda_{\text{CF}}\mathcal{L}_{\text{CF}} + \lambda_{\text{id}}\mathcal{L}_{\text{id}}.
\label{eq:total_loss}
\end{equation}

\subsection{Action Parameterization}
\label{sec:control}
Dynamic impulse manipulation on a pretrained video DiT shares two control design choices across all visual baselines (\cref{alg:phys_icl}).

\subsubsection{Spatial Replica Decoding}
Spatial pooling before $\mathcal{L}_{\text{FM}}$ leaves spatial noise modes unconstrained during Euler integration; we inject independent Gaussian noise per spatial latent location during training and average spatial replicas only at decoding.

\subsubsection{Phase-Indexed Action Chunks}
Observations, histories, and actions are canonicalized in the initial end-effector frame with compact $H_a = 4$ chunks conditioned on $\phi_{\text{phase}}$ to separate launch propulsion from post-release retraction.
Pruning both the probe branch and $g_\psi$ at deployment leaves a single context encoding pass per object.

\section{Experiments}
\label{sec:experiments}

We evaluate \method across three visually disentangled manipulation suites and four tasks from ContextWorld~\cite{an2026contextworld}.

\subsection{Evaluation on Closed-Loop Manipulation}
\label{sec:main_results}

\subsubsection{Simulation Benchmarks}
Three MuJoCo~\cite{todorov2012mujoco} suites hold 3D geometry and diffuse reflectance identical across 160 training, 20 validation, and 20 unseen test instances, where static pre-contact frames yield negative Ridge $R^2(p)$.
Planar Impulse Sliding varies $\mu \in [0.06, 0.13]$ after a clearing push under a $2.0\,\text{cm}$ stopping bound.
Coupled Eccentric Pushing randomizes $(m, c_x, c_y, \boldsymbol{\mu})$ across two prior pushes under $3.0\,\text{cm}$ position and $6.9^\circ$ yaw bounds.
Narrow-Rail Placement launches uniform shells with hidden $(m, c_y, \mu)$ onto a $1.8\,\text{cm}$ rail after Lift and Push clips under $2.5\,\text{cm}$ position, $6.9^\circ$ roll, and $2.0\,\text{cm}$ height gates.
Over $50$ paired resets per seed, strict CCFR requires both matched histories to succeed and both swaps to fail, and continuous CF Win measures $\Pr(\text{Err}_{\text{swap}} > \text{Err}_{\text{own}})$.

\subsubsection{Implementation Details}
All manipulation policies adapt \texttt{Cosmos-Predict2-2B}~\cite{nvidia2025cosmospredict2,kim2026cosmospolicy} for $5{,}000$ steps with rank-32 LoRA and $25\%$ slot dropout.
Execution conditions on 64-step histories and decodes four-step chunks in five Euler steps at $20\,\text{Hz}$.
Loss weights are $\lambda_{\text{traj}}=0.25$ and $\lambda_{\text{CF}}=\lambda_{\text{id}}=0.20$.
We initialize $W_{\text{zero}} \sim \mathcal{N}(0, 10^{-8})$ and clamp $\log\hat{\nu}_\Delta \in [-14, 4]$.

\subsubsection{Baselines}
On the same backbone, inputs, and control recipe, we evaluate No-Context DR~\cite{kim2026cosmospolicy}, Action-only ICL~\cite{yang2026crosscontroller} ($\mathcal{L}_{\text{FM}}$), Ordinary WAM~\cite{zhou2026zerowam} ($\mathcal{L}_{\text{FM}} + \mathcal{L}_{\text{traj}}$), RMA-inspired Privileged SysID~\cite{kumar2021rma} regressing ground-truth $p$ from $C$ during training, and a Privileged Oracle given $p$ at deployment.

\begin{table}[b]
  \caption{\textbf{ContextWorld evaluation~\cite{an2026contextworld}} over $256$ paired episodes on four tasks: 1-step Accuracy ($\%$) and PushT Gain NRE ($\downarrow$).}
  \label{tab:contextworld}
  \centering
  \footnotesize
  \setlength{\tabcolsep}{3.0pt}
  \begin{tabularx}{\columnwidth}{@{}Lcccc@{}}
    \toprule
    \multirow{2}{*}{\textbf{Method}} & \multicolumn{3}{c}{\textbf{1-Step Accuracy ($\%$) $\uparrow$}} & \textbf{Gain} \\
    \cmidrule(lr){2-4}
     & Reacher Mass & PushT Damp. & PushT Fric.$^\dagger$ & \textbf{NRE} $\downarrow$ \\
    \midrule
    No-Context DR~\cite{kim2026cosmospolicy} & $50.0$ & $50.0$ & $33.0$ & $1.000$ \\
    DINO-WM~\cite{zhou2025dinowm} & $50.0$ & $50.2$ & $34.0$ & $0.443$ \\
    Ordinary WAM~\cite{zhou2026zerowam} & $50.0$ & $50.0$ & $33.4$ & $0.125$ \\
    \rowcolor{tablerowgray}
    \textbf{\method (Ours)} & $\mathbf{78.7}$ & $\mathbf{74.2}$ & $\mathbf{51.0}$ & $\mathbf{0.016}$ \\
    \bottomrule
  \end{tabularx}
  \vspace{1pt}
  \raggedright{\scriptsize $^\dagger$Strict tie-as-failure ceiling is $66.0\%$ due to $87/256$ pre-contact pairs.}
\end{table}

\subsubsection{Results on Planar Impulse Sliding}
Calibrating stopping distance from visual deceleration lifts Planar Impulse Sliding success from 46.2\% for Action-only ICL to 80.0\% (\cref{tab:main_closed_loop}), cuts terminal error to $1.89\,\text{cm}$, and raises CCFR from 2.0\% to 56.0\%.

\subsubsection{Results on Coupled Eccentric Pushing}
On Coupled Eccentric Pushing (\cref{tab:main_closed_loop}), \method reaches 41.2\% mean success across seeds and captures 88.6\% of the visual Oracle ceiling.
It beats Action-only ICL on each seed by +3.5, +4.2, and +9.2 points.
Probes on unseen instances lift quadrant friction $R^2$ from 0.02 to 0.28 and raise CF Win from 83.3\% to 94.0\%.

\begin{figure*}[t]
  \centering
  \includegraphics[width=\textwidth]{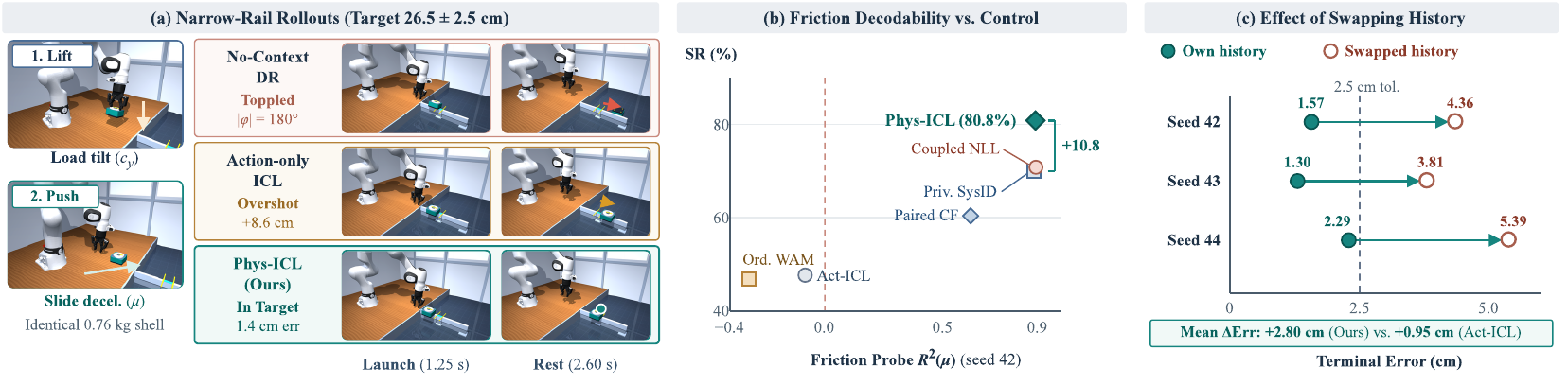}
  \caption{\textbf{Physical evidence in executed control on Narrow-Rail Placement.} \textbf{(a)} Given identical Lift and Push clips on an unseen shell, No-Context DR topples and Action-only ICL overshoots upright, whereas \method stops inside the zone on the first attempt. \textbf{(b)} Seed-42 friction probe $R^2(\mu)$ versus placement success separates modal overwriting ($R^2 < 0$) from ungrounded decodability near $R^2 \approx 0.89$. \textbf{(c)} Swapping histories shifts terminal error past the $2.5\,\text{cm}$ tolerance on all three seeds.}
  \label{fig:evidence}
\end{figure*}

\subsubsection{Results on Narrow-Rail Placement}
Composing Lift and Push histories raises Narrow-Rail success from 48.1\% to 72.3\% across three seeds (\cref{tab:main_closed_loop}) and wins on each seed by +33.1, +31.2, and +8.5 points.
On seed 42 (\cref{fig:evidence}a), \method reaches 80.8\% success versus 47.7\% for Action-only ICL and 46.9\% for Ordinary WAM.
Ridge probes on unseen shells confirm modal overwriting: replacing one push in Push+Push with a lift drops Action-only ICL friction $R^2(\mu)$ from $+0.85$ to $-0.08$ as load $R^2(c_y)$ hits $+1.00$.
Accurate friction decoding alone does not explain this control gain (\cref{fig:evidence}b).
Privileged SysID and Coupled Gauss NLL match $R^2(\mu) \approx 0.89$ yet stall at 70.0\% and 70.8\% success.
Strict CCFR reaches 60.0\% over 38.0\% for Privileged SysID on seed 42, and rises from 24.0\% to 52.7\% across seeds.
Swapping histories on fixed shells raises mean terminal error by $2.80\,\text{cm}$ for \method versus $0.95\,\text{cm}$ for Action-only ICL (\cref{fig:evidence}c).
Even on the lowest-scoring seed, friction probing retains $R^2(\mu)=+0.90$, and 66 of 102 misses remain upright past the $2.5\,\text{cm}$ gate.

\begin{table}[!b]
  \caption{\textbf{Narrow-Rail ablations} ($260$ episodes, $50$ pairs on seed $42$; Err in $\text{cm}$).}
  \label{tab:ablations}
  \centering
  \footnotesize
  \setlength{\tabcolsep}{2.5pt}
  \begin{tabularx}{\columnwidth}{@{}Llccc@{}}
    \toprule
    \textbf{Variant} & \textbf{Prompt} & \textbf{SR} $\uparrow$ & \textbf{Err} $\downarrow$ & \textbf{CCFR} $\uparrow$ \\
    \midrule
    \method (Push only) & Push+Push & $22.7$ & $3.29$ & $0.0$ \\
    \method (Lift only) & Lift+Lift & $44.6$ & $3.08$ & $18.0$ \\
    \addlinespace[2pt]
    w/o Motion Diff.$^\star$ & Lift+Push & $40.8$ & $3.45$ & $16.0$ \\
    w/o Motion Target (RGB) & Lift+Push & $76.9$ & $1.56$ & $42.0$ \\
    \addlinespace[2pt]
    Ordinary WAM & Lift+Push & $46.9$ & $2.94$ & $26.0$ \\
    Action-only ICL & Lift+Push & $47.7$ & $2.96$ & $26.0$ \\
    Unweighted Paired CF & Lift+Push & $60.4$ & $2.43$ & $26.0$ \\
    Coupled Gauss NLL & Lift+Push & $70.8$ & $1.70$ & $54.0$ \\
    Privileged SysID (GT $p$) & Lift+Push & $70.0$ & $1.56$ & $38.0$ \\
    \rowcolor{tablerowgray}
    \textbf{\method ($M=16$)} & Lift+Push & $80.8$ & $1.55$ & $\mathbf{60.0}$ \\
    \addlinespace[2pt]
    \method (Order Swap) & Push+Lift & $79.6$ & $1.54$ & $\mathbf{60.0}$ \\
    \method ($M=4$) & Lift+Push & $\mathbf{85.4}$ & $\mathbf{1.40}$ & $56.0$ \\
    \bottomrule
  \end{tabularx}
  \vspace{1pt}
  \raggedright{\scriptsize $^\star$At $2{,}500$ steps, where matched \method reaches $59.2\%$ SR ($2.21\,\text{cm}$).}
\end{table}

\subsection{Evaluation on ContextWorld}
\label{sec:public}
Matched single-regime training on four ContextWorld tasks (\cref{tab:contextworld}) tests passive prediction via pairwise accuracy (ties fail) and response-normalized error (NRE).
DINO-WM and Ordinary WAM capture action scaling on PushT Gain yet stay near chance on contact dynamics.
\method lifts accuracy after one step to 78.7\%, 74.2\%, and 51.0\% on contact tasks, cuts Gain NRE by $7.8\times$ over Ordinary WAM to 0.016, and retains 69.7\% five-step accuracy on PushT Damping.

\subsection{Ablation Study}
\label{sec:ablation}

\subsubsection{Ablation on Cross-Primitive Histories}
Single-primitive 64-step prompts expose one physical axis (\cref{tab:ablations}): Push+Push topples at 22.7\% success, and Lift+Lift misjudges braking at 44.6\%.
Lift+Push reaches 80.8\%, and reversed Push+Lift retains 79.6\% (71.8\% across seeds).

\subsubsection{Ablation on Counterfactual Supervision}
Frozen RGB VAE supervision without motion targets reaches 76.9\% success (\cref{tab:ablations}) and surpasses Privileged SysID.
Unweighted paired CF drops to 60.4\% ($R^2(\mu)=+0.62$) under unexcited probe noise, and coupled Gauss NLL degrades Lift+Lift to 38.5\%.
Detached gating reaches 80.8\% and separates contact from pre-contact pairs at 1.000 AUROC.

\subsubsection{Ablation on Motion Differencing}
Removing temporal differencing (\cref{eq:visnorm}) drops $2{,}500$-step Narrow-Rail success from 59.2\% to 40.8\% with negative friction probing.
Replacing $W_{\text{zero}}$ with $\text{LN}\times 0.3$ scaling likewise drops Planar Sliding from 80.0\% to 47.3\%.

\subsubsection{Ablation on Context Slot Capacity}
Every tested slot capacity beats Action-only ICL on Narrow-Rail Placement.
Setting $M=4$ averages $75.3 \pm 10.2\%$ across seeds and reaches 85.4\% on seed 42 (\cref{tab:ablations}).
Masking sensitivity vectors between policy and probe heads align at $\cos = 0.9999$, confirming shared utilization.

\subsection{Analysis of Physical Adaptation}
\label{sec:analysis}

\subsubsection{Control Parameterization}
Spatial pooling before $\mathcal{L}_{\text{FM}}$ drops the Sliding Oracle to 3.2\%, and unconditioned $H_a=16$ chunks drop the Rail Oracle to 6.0\%.

\subsubsection{Inference Latency}
Pruning the probe branch yields $14\,\text{ms}$ context encoding per object and $195\,\text{ms}$ per $200\,\text{ms}$ four-step chunk on one A800 GPU.

\subsubsection{Scope}
Training $\mathcal{L}_{\text{CF}}$ pairs matched-$o_0$ resets, and one-step supervision drops to 52.9\% five-step accuracy on oscillatory Reacher.
Future evaluations will test Lift versus Push swaps alongside graded offsets $\delta o_0$ under linear compensation, and compare single-step against multi-step supervision on Reacher phase drift.

\section{Conclusion}
\label{sec:conclusion}

The same opaque shell can land upright and still slide past its target.
\method turns the wrist load felt during a routine lift and the deceleration seen during a clearing push into calibrated control on the first attempt across primitives with fixed weights.
Routing paired trajectory differences through an isolated context bank with detached identifiability gating preserves complementary cues and connects decodable physics to feedback braking without privileged labels.
Across manipulation benchmarks and ContextWorld, \method consistently outperforms action-only imitation, unpaired world--action models, and privileged parameter regression without dedicated probing or online rollout planning.

\clearpage
\bibliographystyle{plainnat}
\bibliography{main}

\end{document}